\documentclass[pdflatex,sn-basic,Numbered,iicol]{sn-jnl}

\usepackage{graphicx}%
\usepackage{multirow}%
\usepackage{amsmath,amssymb,amsfonts}%
\usepackage{xcolor}%
\usepackage{textcomp}%
\usepackage{booktabs}%
\usepackage{array}%

\begin{document}

\title[When does synthetic calligraphy help historical Arabic OCR?]{When Does Synthetic Calligraphy Help? A Controlled Study of Transfer to Historical Arabic Text Recognition}

\author[1]{\fnm{Omar} \sur{Ramadan}}\email{oor02@mail.aub.edu}
\author[1]{\fnm{Tamara} \sur{Fakih}}\email{tmf14@mail.aub.edu}
\author[1]{\fnm{Dana} \sur{Kossaybati}}\email{dak39@mail.aub.edu}
\author[1]{\fnm{Lynn} \sur{Ariss}}\email{laa100@aub.edu.lb}
\author[1]{\fnm{Taline} \sur{Chehade}}\email{tmc11@mail.aub.edu}
\author*[1]{\fnm{Mariette} \sur{Awad}}\email{mariette.awad@aub.edu.lb}

\affil[1]{\orgdiv{Department of Electrical and Computer Engineering}, \orgname{American University of Beirut}, \orgaddress{\city{Beirut}, \country{Lebanon}}}

\abstract{Synthetic text lines rendered from calligraphy fonts can ease the scarcity of annotated historical Arabic manuscripts, but reported benefits often rest on test sets that mix synthetic and real lines, on page-sharing splits or on weak baselines. We ask when synthetic calligraphy helps a recogniser read real historical Arabic, using the HICMA manuscript lines, the CalligraNet synthetic corpus and, as a zero-shot test, the Muharaf collection. We rebuild HICMA with a duplicate audit and a source-grouped split (in a random line-level split, 78.1\% of test lines came from pages also represented in training; the audit identified 259 duplicate pairs, 57 with conflicting transcriptions), and compare training regimes at equal optimisation budgets with controls that fix the amount of data, the share of real lines and the style balance; uncertainty over pages and over seeds is separated, and paired contrasts are judged against an equivalence margin. With all 4,010 labelled lines, for TrOCR, adding 6,340 synthetic lines at the natural real-style mix met the $\pm1$ CER point equivalence criterion ($-0.3$ points, 95\% CI $[-0.9, 0.4]$). For QARI-OCR, both comparisons of the style-balanced mixing recipe were inconclusive. At 8,000 steps, the TrOCR mixing recipe scored 5.0 CER points worse than real-only training and 9.5 points better than the size- and style-matched augmentation control. With 1,000 labelled lines synthetic data lowers TrOCR CER by 5.4 points $[3.7, 7.3]$, whereas equal-volume augmentation does not, and on Muharaf it lowers CER by 5.6 to 11.0 points across the three budgets, although absolute error stays above 60\%. We found no conclusive improvement in HICMA recognition from style or text matching, or from the image transformations tested. Feature distances separated domains but did not consistently explain the observed transfer effects.}

\keywords{Arabic calligraphy, historical manuscripts, text recognition, synthetic data, domain gap, label efficiency, evaluation protocol}

\maketitle

\section{Introduction}\label{sec:intro}

Arabic calligraphy is a living tradition recognised by UNESCO as intangible cultural heritage~\cite{unesco2021calligraphy}, and large collections of calligraphic and manuscript material remain undigitised in searchable form. Reading such material is hard even before degradation is considered: letters are stretched, stacked and joined into dense ligatures, baselines curve, and the same sentence looks very different in Naskh, Thuluth, Diwani, Kufic or Muhaqqaq~\cite{kasem2023survey}. Historical manuscripts add faded ink, uneven backgrounds and scanning artefacts.

Public training data for this setting is scarce. The HICMA collection~\cite{ismail2023hicma} is the most comprehensive annotated resource for calligraphic and manuscript lines, but it holds only about five thousand lines and is dominated by Naskh (74\%). Text lines rendered from digital calligraphy fonts offer unlimited labelled text in styles that real data lacks, and we have released such a corpus, CalligraNet~\cite{ariss2026csad}. The question this paper addresses is not how to build such a corpus, which is described in~\cite{ariss2026csad}, but \emph{when} it helps a recogniser read real manuscripts, and why.

Answering that question requires evaluation practices that earlier comparisons often lacked. Test lines must come from pages and sources that training never sees, and exact or near-duplicate images must not straddle the split. The test set must contain real lines only. The synthetic condition must be compared with a control that has the same amount of training data, the same share of real lines and the same style balance, otherwise the effect of the synthetic images cannot be separated from the effect of the data recipe around them. Differences must be judged against both the variability of the test pages and the variability of training, and ``no benefit'' must be tested against an explicit margin instead of inferred from a confidence interval that merely contains zero.

We organise the study around three research questions.
\begin{itemize}
\item[\textbf{RQ1}] How does the benefit of synthetic lines depend on the number of labelled real lines, and is it more than the benefit of simply training on more augmented copies of them?
\item[\textbf{RQ2}] Which properties of the synthetic lines matter: their style and text statistics, or the scale, texture and geometry of their images?
\item[\textbf{RQ3}] Do the effects measured on the home collection carry over, without any adaptation, to an independent historical collection, and can distances between feature distributions explain them?
\end{itemize}

\textbf{Contributions.}
\begin{enumerate}
\item An audited and reproducible benchmark for HICMA: a manifest of every line, duplicate detection with four independent methods and manual adjudication, a source-grouped split with the affected lines excluded, and an evaluation protocol with a frozen Arabic normalisation, page-level and seed-level uncertainty, and an equivalence margin (Section~\ref{sec:data}).
\item A controlled comparison of training regimes for two competent recognisers of different kinds, a pretrained transformer text recogniser and an Arabic vision-language model, with paired contrasts, a decomposition of the usual mixing recipe, and a label-budget study (Sections~\ref{sec:setup}--\ref{sec:results}).
\item Evidence that the effect of synthetic calligraphy is conditional: for TrOCR, synthetic lines met the equivalence criterion at 4,010 real lines, reduced CER at 1,000 lines and improved transfer to Muharaf at all three budgets, together with controls on which image properties matter (Sections~\ref{sec:budget}--\ref{sec:controls}).
\item A negative result on explanation: feature-space distances separated the domains but did not consistently track transfer gains in the comparisons tested (Section~\ref{sec:distance}).
\end{enumerate}

\section{Related work}\label{sec:related}

\textbf{Arabic and historical text recognition.} Surveys~\cite{kasem2023survey,najam2023arabicocr} trace the progression from segmentation-based pipelines to CNN--RNN recognisers trained with connectionist temporal classification (CTC)~\cite{graves2006ctc,shi2017crnn,puigcerver2017multidimensional} and, more recently, to transformer and vision-language recognisers~\cite{li2023trocr,wasfy2025qari}. Standard Arabic handwriting benchmarks such as IFN/ENIT~\cite{pechwitz2002ifnenit} and KHATT~\cite{mahmoud2014khatt} target modern handwriting rather than calligraphy. For historical Arabic, Muharaf~\cite{saeed2024muharaf} provides line-level transcriptions of handwritten manuscript pages, and HATFormer~\cite{chan2024hatformer} adapts a transformer recogniser to it, which motivates our choice of a pretrained transformer recogniser as the primary model.

\textbf{Calligraphy data.} HICMA~\cite{ismail2023hicma} provides line transcriptions with style labels for calligraphy and manuscripts; Calliar~\cite{alyafeai2021calliar} offers stroke-level annotation of online calligraphy. Online handwriting recognition can exploit the order in which strokes are drawn. Hajj and Awad~\cite{hajj2012isolated} used pen trajectories and multi-stage support vector machines to recognise isolated handwritten letters. Historical manuscript images preserve the visible traces of the pen but do not record its movements over time. Recognising a complete line therefore requires inferring the character sequence from the spatial arrangement of the ink. Earlier work on calligraphic images concentrates on style classification~\cite{kaoudja2021calligraphystyle} and generation~\cite{sumayli2025calligraphygen}; transcription of calligraphic lines from degraded images has received less attention.

\textbf{Synthetic data for text recognition.} Rendering text with fonts and compositing it on backgrounds is a standard way to obtain unlimited labelled data for scene-text recognition~\cite{jaderberg2014synthetic,gupta2016synthtext,krishnan2016synthetic}. Its value depends on how closely rendered images resemble real ones, and two remedies are usual: making the synthetic images more realistic, in the spirit of domain randomisation~\cite{tobin2017domain}, and training in two stages. Whether a mismatch hurts is a transfer question: sources that differ too much from the target can cause negative transfer~\cite{wang2019negative}, and datasets carry biases that evaluation on a single collection hides~\cite{torralba2011bias}. We test both effects for calligraphic lines against controls that isolate what the synthetic images add.

\textbf{Measuring domain shift.} Shift between feature distributions is commonly quantified with a classifier two-sample test or with the maximum mean discrepancy (MMD)~\cite{gretton2012kernel}, motivated by bounds on target error in terms of source--target divergence~\cite{bendavid2010theory}. We compute both on frozen recogniser features and ask whether they predict the observed effects, instead of assuming that they do.

\textbf{Evaluation practice.} Document datasets contain many lines from the same page, writer or manuscript, so random line-level splits let models see near-identical pages in training and test. We make this check systematic, with duplicate detection by several methods and a split grouped by source. We also depart from common practice in how differences are reported: paired contrasts are pooled over seeds with a bootstrap that resamples both seeds and test pages, and ``no effect'' is judged against a margin by an equivalence criterion~\cite{schuirmann1987comparison}.

\section{Data and benchmark}\label{sec:data}

\begin{figure*}[t]
\centering
\includegraphics[width=0.92\textwidth]{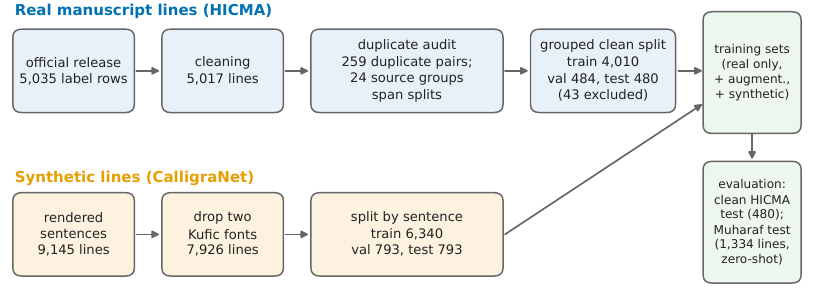}
\caption{Data flow. Real lines are cleaned, audited for duplicates and split by source; synthetic lines are split by sentence. Models are trained on mixtures of the two and evaluated on the clean HICMA test lines and, without adaptation, on Muharaf.}
\label{fig:pipeline}
\end{figure*}

Figure~\ref{fig:pipeline} summarises the data flow. HICMA provides the real training, validation and test lines; CalligraNet provides the synthetic training lines; Muharaf provides an independent zero-shot test.

\subsection{Real lines: HICMA}\label{sec:hicma}
We use the official HICMA release~\cite{ismail2023hicma} (CC BY-NC 4.0), downloaded from \url{https://hicma.net} (files dated December 2023). The download page reports 5,031 images; its label files list 5,035 rows, each with a transcription and a style label (Naskh, Thuluth, Diwani, Kufic, Muhaqqaq). We retained 5,017 of the 5,035 annotation rows. Three rows referred to missing image files, eight repeated an image filename, and seven were excluded during initial cleaning. HICMA is dominated by Naskh, with only a few dozen Kufic and Muhaqqaq lines (Table~\ref{tab:splits}), and its transcriptions contain no punctuation or diacritics.

\subsection{Synthetic lines: CalligraNet}\label{sec:calligranet}
\begin{figure*}[t]
\centering
\includegraphics[width=\textwidth]{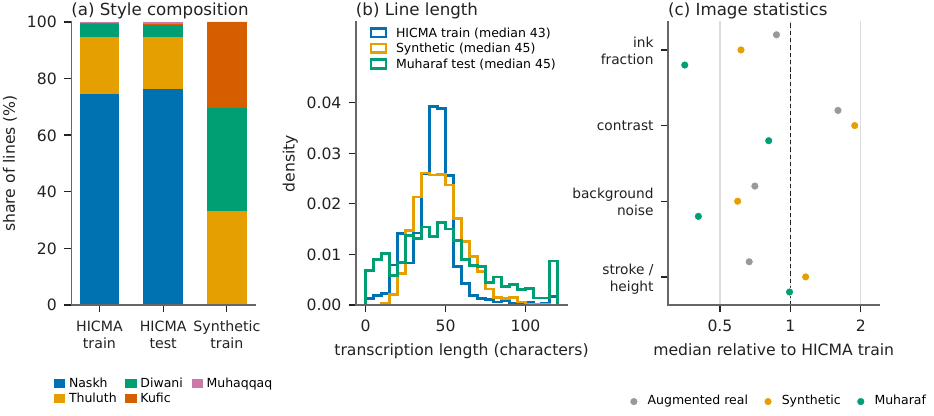}
\caption{Real, synthetic and external data. (a) Style composition. (b) Distribution of transcription length. (c) Low-level image statistics of 1,000 sampled lines per set, relative to the HICMA training lines (dashed line = 1): the synthetic lines have higher contrast, less background noise and less ink; Muharaf lines have the lowest ink fraction and contrast.}
\label{fig:data}
\end{figure*}

CalligraNet~\cite{ariss2026csad} renders Arabic sentences~\cite{alselwi2024sentences} with digital calligraphy fonts (Diwani, Kufic, Thuluth) on a $5000\times600$ canvas. We use the working copy of 9,145 lines and remove the 1,219 lines of two Kufic fonts whose rendering of letter points is unreliable, which leaves 7,926 lines from 16 fonts. Each sentence is rendered once and sentences are split into 6,340 training, 793 validation and 793 test lines, so no sentence appears in two splits. The synthetic text is modern conversational Arabic: 95\% of the sentences contain punctuation and 22\% contain diacritics, whereas HICMA transcriptions contain neither, and only 34.7\% of the word tokens of the real test lines occur anywhere in the synthetic training text, against 84.9\% for the real training text. The synthetic corpus has no Naskh and no Muhaqqaq (Fig.~\ref{fig:data}a).

\begin{figure}[t]
\centering
\includegraphics[width=\columnwidth]{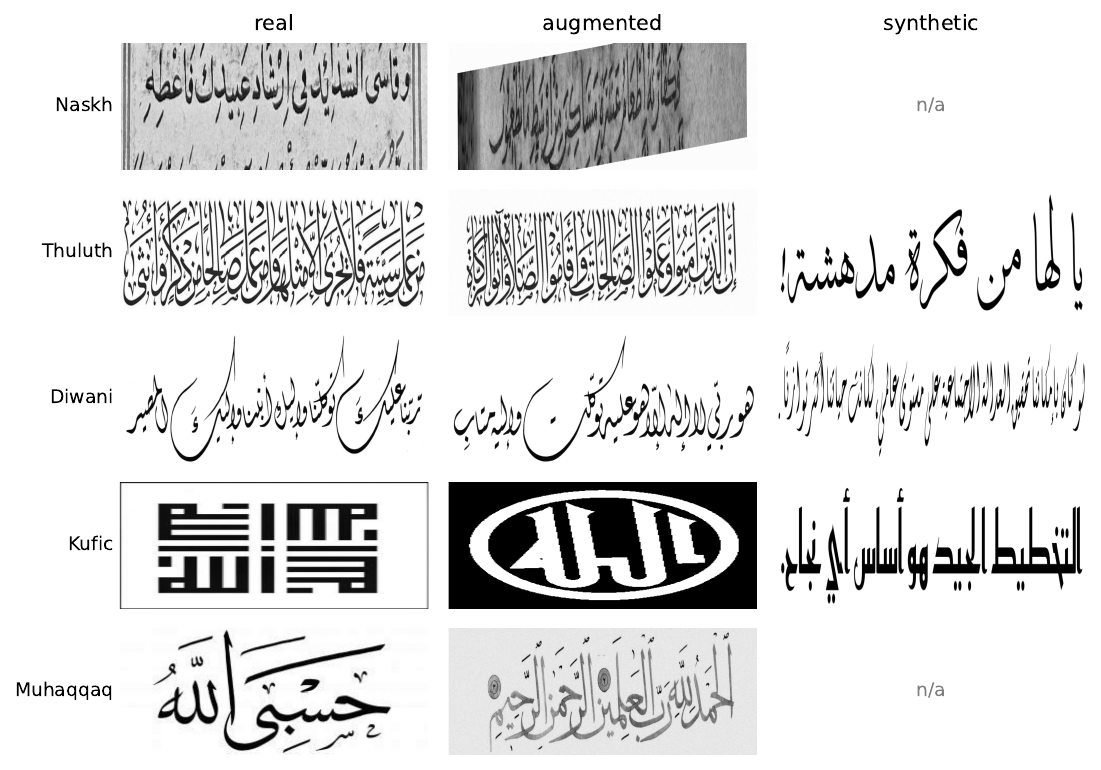}
\caption{Real lines, augmented copies of real lines, and synthetic lines, by style. The synthetic corpus has no Naskh or Muhaqqaq.}
\label{fig:samples}
\end{figure}

Raw renders occupy only about a third of the canvas height, so after resizing to a common height the glyphs are roughly three times smaller than in the tightly cropped real lines. Unless stated otherwise, synthetic renders are cropped to their ink bounding box with a 5\% margin before resizing; Section~\ref{sec:controls} tests what this choice matters for. Figure~\ref{fig:samples} shows lines from each source.

\subsection{Duplicate audit and clean split}\label{sec:splits}
HICMA lines from the same page share writer, paper and degradation, and some pages occur under more than one name. A random line-level split stratified by style, as used in earlier work on this corpus, places 78.1\% of its test lines on pages that also supply training lines. We therefore audit the whole collection before splitting. A manifest records, for every line, the original file, set, page, style, transcription, normalised transcription and cryptographic and perceptual image hashes. Candidate duplicate pairs across pages are generated by four independent methods (exact hashes, 256-bit difference hashes, thumbnail correlation and frozen-network embeddings). Pairs that match by exact hash, or by both a very close difference hash and a high thumbnail correlation, are accepted automatically (84 pairs); the other 279 candidate pairs that cross a split boundary are adjudicated by aligned ink overlap and visual inspection (175 duplicates, 104 not). In all, 259 pairs are confirmed duplicates, 57 of them with different transcriptions, which exposes label noise in the release; the confirmed pairs merge pages into 24 source groups that span splits (template artworks such as the bismillah header, re-saved copies, and one page photographed twice).

The final split is grouped by source. Training is unchanged at 4,010 lines, so every model trained on the earlier split remains valid; validation and test lines whose source group also occurs in training are excluded (43 lines). The clean primary test set has 480 lines from 197 source groups, the validation set 484 lines (Table~\ref{tab:splits}). Of the clean test lines 11.3\% have a transcription that also occurs in training (repeated verses and formulae); results are therefore also reported on the text-novel subset. Kufic and Muhaqqaq have too few test lines (2 and 4) for per-style claims, and Diwani (19 lines) is only indicative, so per-style results are given for Naskh, Thuluth and Diwani with that caveat.

\begin{table}[t]
\caption{Real HICMA lines per style: training, validation and clean test sets, and lines excluded by the duplicate audit.}\label{tab:splits}
\begin{tabular}{@{}lrrrr@{}}
\toprule
Style & Train & Val & Test & Excl. \\
\midrule
Naskh & 2,985 & 369 & 366 & 12 \\
Thuluth & 808 & 84 & 89 & 24 \\
Diwani & 185 & 28 & 19 & 5 \\
Kufic & 21 & 1 & 2 & 2 \\
Muhaqqaq & 11 & 2 & 4 & 0 \\
\midrule
Total & 4,010 & 484 & 480 & 43 \\
\bottomrule
\end{tabular}
\end{table}

\subsection{External collection: Muharaf}\label{sec:muharaf}
As an independent test we use the public part of Muharaf~\cite{saeed2024muharaf}: 1,334 test lines from handwritten nineteenth- to twenty-first-century manuscripts, distributed under a CC BY-NC-SA licence. It differs from HICMA in writing type (handwritten letters rather than calligraphy), image statistics (Fig.~\ref{fig:data}c) and text, and it has no style labels. No Muharaf image or transcription is used for training, validation or model selection; every model is applied to it as it is. Because the distributed split carries no page identifiers, intervals on Muharaf are over lines only and are therefore somewhat optimistic.

\subsection{Training regimes}\label{sec:regimes}
Table~\ref{tab:regimes} defines the regimes. Within each recogniser, we held the number of optimisation steps and sampled lines constant across training regimes, and sampled lines at random from each regime's training rows. D1 contains the 4,010 real lines. D2 balances the styles to 4,000 lines each by offline augmentation of real lines (Albumentations~\cite{buslaev2020albumentations}, style-dependent strength), giving 20,000 rows. D2-large adds further augmented lines until it matches D3 in size and style mix. D3 adds all 6,340 synthetic lines to D2 and is the recipe used in earlier work on this corpus. These definitions let us ask the two pre-specified questions: whether D3 is better than D1, and whether D3 is better than D2-large, which has the same size and style mix but contains no synthetic image.

D3 differs from D1 in two ways at once: it adds synthetic lines, and it rebalances styles by offline augmentation. To separate them we add D1S, the real training lines repeated to the same 20,000 rows with their natural style mix, plus the same 6,340 synthetic lines. D1S--D1 then isolates the effect of adding synthetic lines at a fixed real-line distribution, and D3--D1S the effect of the style-balancing augmentation. For the label-budget study (Section~\ref{sec:budget}), nested style-stratified subsets of $n\in\{100, 1000\}$ real lines are drawn repeatedly (two draws at 100, five at 1,000); at each $n$, the three conditions are the subset repeated to 20,000 rows (real only), plus the same 6,340 synthetic lines (synthetic), or plus 6,340 offline-augmented copies of the subset (augmentation, an equal-volume control). At $n=4{,}010$ these are D1, D1S and the corresponding augmentation condition.

\begin{table*}[t]
\caption{Training regimes. Rows denote the pool of training entries. Within each recogniser, all regimes draw the same total number of samples.}\label{tab:regimes}
\small\setlength{\tabcolsep}{4pt}
\begin{tabular}{@{}lp{0.52\textwidth}rr@{}}
\toprule
Regime & Content & Rows & Synthetic (\%) \\
\midrule
D1 & the 4,010 real training lines & 4,010 & 0 \\
D1S & D1 repeated to 20,000 rows + 6,340 synthetic lines & 26,340 & 24.1 \\
D2 & real lines balanced to 4,000 per style by offline augmentation & 20,000 & 0 \\
D2-large & D2 + extra augmentation, matched in size and style mix to D3 & 26,340 & 0 \\
D3 & D2 + 6,340 synthetic lines & 26,340 & 24.1 \\
Budget conditions & subset of $n$ real lines repeated to 20,000 rows, alone / + synthetic / + augmented copies & 20,000--26,340 & 0 / 24.1 / 0 \\
Added-line selections & D2 + 3,000 lines: random / style- / length- / style-and-length-matched synthetic, or augmented real & 23,000 & 0 or 13.0 \\
Image controls & D1S with the synthetic images modified one factor at a time & 26,340 & 24.1 \\
\bottomrule
\end{tabular}
\end{table*}

\section{Recognisers, training and evaluation}\label{sec:setup}

\subsection{Recognisers}
\textbf{TrOCR.} The primary recogniser is a pretrained transformer text recogniser, TrOCR-base~\cite{li2023trocr} (stage-1 checkpoint, 334M parameters, all trained), whose use for historical Arabic follows~\cite{chan2024hatformer}. Lines are converted to grayscale and resized to $384\times384$ by the model's processor. Training uses AdamW~\cite{loshchilov2019adamw} with learning rate $5\times10^{-5}$, weight decay 0.01, 500 warm-up steps and linear decay, 8,000 steps of 16 lines, that is 128,000 samples (batch 4, four accumulation steps), mixed precision, and on-the-fly augmentation common to all regimes (stretch, shear, rotation, stroke-width change, blur, contrast and noise). The checkpoint with the lowest character error rate (CER) on the real validation lines, evaluated every 500 steps, is used; decoding is beam search with three beams. The recipe was fixed on D1 using validation CER only and then used unchanged for every regime, so tuning cannot favour synthetic data.

\textbf{QARI-OCR.} The second recogniser is QARI-OCR~\cite{wasfy2025qari}, an Arabic OCR model obtained by adapting Qwen2-VL-2B-Instruct~\cite{wang2024qwen2vl} with low-rank adaptation (LoRA)~\cite{hu2022lora}. We start from the released adapter on the bf16 base model and continue training LoRA parameters (rank 16, $\alpha=32$, 29.0M parameters, vision tower frozen) with the prompt ``Below is an image of Arabic calligraphy. Extract the exact Arabic text from this image.'' and loss on the transcription only, learning rate $2\times10^{-4}$ with linear warm-up and decay, 12,000 samples (750 optimiser steps of 16 lines) and greedy decoding. The final step is used. Generated text is post-processed only by removing an English lead-in line and surrounding quotation marks. Used zero-shot, QARI-OCR does not read these manuscripts (it produces long, partly non-Arabic continuations), so adaptation is part of the method.

\textbf{CTC baselines.} We also trained a CNN--Swin--CTC recogniser~\cite{liu2021swin,graves2006ctc} from scratch (80,000 steps), and a recurrent CRNN~\cite{puigcerver2017multidimensional}. With 4,010 real lines they memorised the training lines and did not read real lines competently (71.5 CER for the best, one seed), and the recurrent variants stayed at a blank-output solution, so we do not use CTC models trained from scratch for the controlled comparisons; Section~\ref{sec:limits} comments on this.

\textbf{Replication and cost.} TrOCR regimes D1, D1S, D2-large and D3 use five seeds; the image controls use three; the budget study uses five draws at $n=1{,}000$ and $4{,}010$ and two at $n=100$. QARI-OCR regimes D1, D2-large and D3 use five seeds and the added-line selections three. A TrOCR run takes about 0.7 GPU-hours on an A100 (three run concurrently), a QARI-OCR run about 2.5 hours on an L4; the experiments comprise 61 TrOCR and 31 QARI-OCR runs.

\subsection{Evaluation protocol}\label{sec:eval}
\textbf{Normalisation and metrics.} The primary profile applies Unicode NFKC, removes tatweel, diacritics, Quranic marks, punctuation and invisible format characters, and collapses whitespace, because HICMA transcriptions have none of these marks; a looser profile additionally folds alef, yeh and teh-marbuta variants. CER is the corpus-level edit distance divided by the total reference length. We also report WER, the CER on the text-novel lines, per-style CER and error types.

\textbf{Uncertainty.} Two sources of variation are kept separate. Test-set uncertainty is a percentile bootstrap that resamples source groups (pages) with their lines, never lines individually, since lines from one page are not independent. Training uncertainty is the variation across seeds or draws. For a contrast between regimes A and B, the paired difference in CER is computed on identical test lines and seeds; the pooled effect is the mean over seeds, with a 95\% interval from a two-level bootstrap that resamples seeds and then pages. Muharaf intervals resample lines.

\textbf{Pre-specified contrasts and equivalence.} Two primary contrasts were fixed before the additional runs: D3 minus D1 and D3 minus D2-large. All other contrasts (D1S, label budget, controls, added-line selections) are secondary and are reported with the same machinery. Following equivalence testing~\cite{schuirmann1987comparison}, ``no effect'' is claimed only if the 90\% interval of the pooled difference lies within $\pm1$ CER point; a 95\% interval that merely contains zero is called inconclusive. Model selection uses the real validation lines only, and no test line influences any choice.

\section{Results}\label{sec:results}

CER is in percent and means are over seeds with standard deviation; intervals are 95\%. The clean HICMA test has 480 lines unless stated, Muharaf 1,334.

\subsection{Pre-specified contrasts and their decomposition}\label{sec:primary}

\begin{figure*}[t]
\centering
\includegraphics[width=\textwidth]{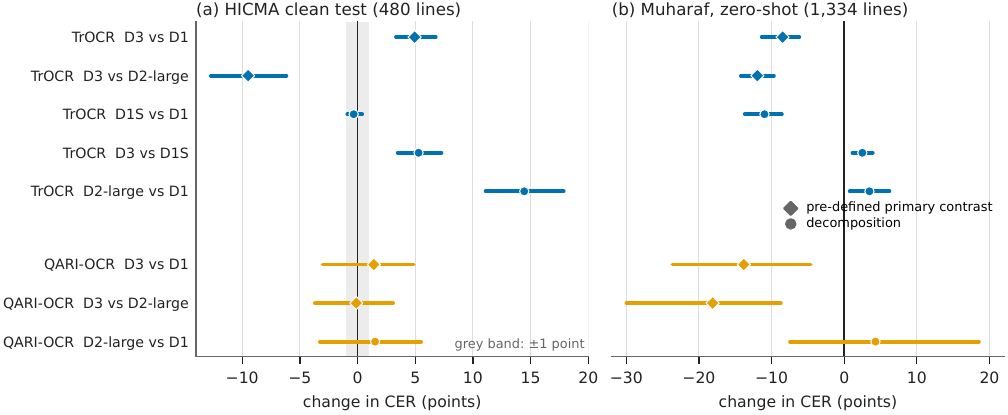}
\caption{Pooled paired differences in CER (points) between training regimes, with 95\% intervals from the bootstrap over seeds and test pages (Muharaf: over lines). Negative values mean that the first regime reads better. Diamonds are the two pre-specified contrasts. The grey band is the $\pm1$ point equivalence margin.}
\label{fig:contrasts}
\end{figure*}

Table~\ref{tab:main} and Figure~\ref{fig:contrasts} give the central comparison (all pooled contrasts with their intervals are in the figure). For the pretrained transformer recogniser (TrOCR), D3 is worse than D1 ($+5.0$ [3.3, 6.8]) and better than D2-large ($-9.5$ [$-12.7$, $-6.2$]); for the vision-language model (QARI-OCR) both contrasts are inconclusive ($+1.4$ [$-3.0$, 4.9] and $-0.1$ [$-3.7$, 3.1]), and with a margin of one point we can neither show that synthetic data helps nor that it is equivalent. Read alone, the TrOCR result would suggest that synthetic data hurts.

The decomposition shows otherwise. Adding the synthetic lines to the real lines at their natural style mix (D1S) changes CER by only $-0.3$ [$-0.9$, 0.4], inside the equivalence margin: with all 4,010 labelled lines, the synthetic lines are neutral. With the synthetic lines held fixed, replacing the natural real-line mix with the style-balanced augmentation pipeline increased CER by 5.3 points [3.5, 7.3] at 8,000 steps. The style-balanced augmentation alone (D2-large against D1) costs 14.4 [11.1, 17.9] points. It also degrades every style (Table~\ref{tab:style}) and roughly doubles the substitution rate (Table~\ref{tab:errors}). At 8,000 steps, TrOCR achieved a 9.5-point lower CER with D3 than with D2-large. This comparison measures the effect of replacing additional augmented real lines with synthetic lines. It cannot establish how much of the gain came from adding synthetic lines, removing augmented examples, or an interaction between the two. A comparison against D2-large would therefore overstate the value of synthetic data, and a comparison against D1 would overstate its harm; D1S is the appropriate control.

\begin{figure}[t]
\centering
\includegraphics[width=\columnwidth]{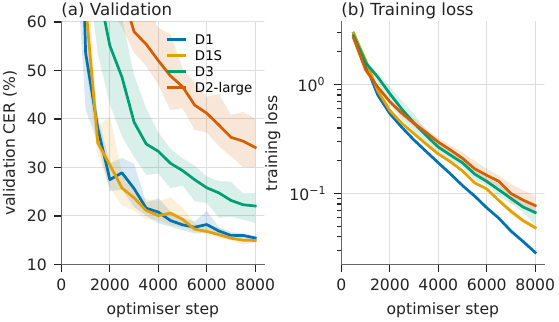}
\caption{Validation CER and training loss of the TrOCR regimes (mean over five seeds; band: minimum to maximum). D3 and D2-large have not converged at the end of the budget.}
\label{fig:curves}
\end{figure}

One caveat concerns the equal-step budget. Figure~\ref{fig:curves} shows that D1 and D1S converge by about 5,000 steps, whereas D3 and especially D2-large are still improving at step 8,000. Their gaps to D1 would probably shrink with longer training, so the sizes of the D3 and D2-large penalties are specific to this budget; the conclusion that D1S is the right control, and that D1S and D1 are equivalent, is not affected, since both have converged.

\begin{table*}[t]
\caption{CER (\%, mean $\pm$ standard deviation over seeds) by regime, on the clean HICMA test and, zero-shot, on Muharaf. TrOCR: five seeds; QARI-OCR: five seeds, except D2 (one seed). D1S was run with TrOCR only.}\label{tab:main}
\begin{tabular}{@{}llrcccc@{}}
\toprule
 & & Synth. & \multicolumn{2}{c}{TrOCR} & \multicolumn{2}{c}{QARI-OCR} \\
\cmidrule(lr){4-5}\cmidrule(lr){6-7}
Regime & Content & (\%) & HICMA & Muharaf & HICMA & Muharaf \\
\midrule
D1 & real lines only & 0 & 14.8 $\pm$ 0.1 & 72.8 $\pm$ 2.8 & 15.9 $\pm$ 2.5 & 82.0 $\pm$ 13.2 \\
D1S & real (repeated) + synthetic & 24 & 14.5 $\pm$ 0.3 & 61.8 $\pm$ 1.2 & --- & --- \\
D2 & real, balanced by augmentation & 0 & --- & --- & 21.1 & --- \\
D2-large & D2 + more augmentation & 0 & 29.3 $\pm$ 3.7 & 76.3 $\pm$ 1.3 & 17.5 $\pm$ 1.7 & 86.3 $\pm$ 10.9 \\
D3 & D2 + synthetic & 24 & 19.8 $\pm$ 1.8 & 64.3 $\pm$ 1.8 & 17.3 $\pm$ 1.1 & 68.2 $\pm$ 4.9 \\
\bottomrule
\end{tabular}
\end{table*}

\subsection{Label budget}\label{sec:budget}

\begin{figure*}[t]
\centering
\includegraphics[width=\textwidth]{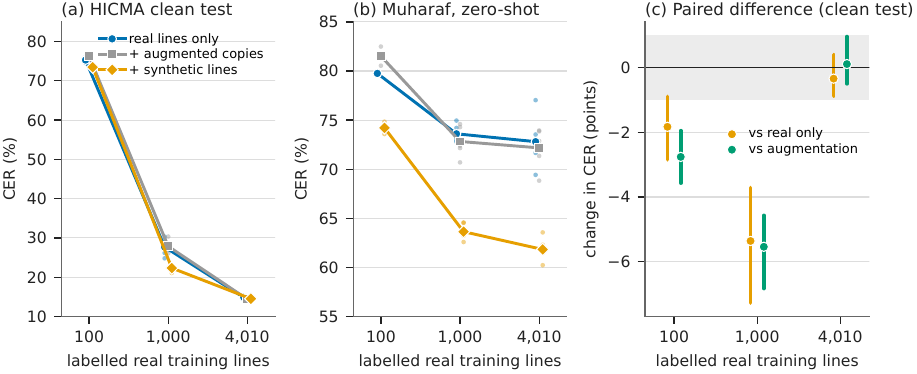}
\caption{Label budget (TrOCR). CER on (a) the clean HICMA test and (b) Muharaf as a function of the number of labelled real training lines, for real lines only, with augmented copies, and with synthetic lines; small dots are individual draws, markers are means. (c) Paired difference in CER between synthetic and real-only or augmentation conditions on the clean test, with 95\% intervals; grey band: $\pm1$ point.}
\label{fig:budget}
\end{figure*}

RQ1 asks how the effect depends on the number of labelled lines (Fig.~\ref{fig:budget} and Table~\ref{tab:budget}). At $n=4{,}010$, synthetic lines are neutral, as above. At $n=1{,}000$ they lower CER from $27.7\pm2.3$ to $22.3\pm0.8$, a change of $-5.4$ [$-7.3$, $-3.7$] points across five paired draws, while the equal-volume control of augmented copies of the same lines does not help ($27.9\pm1.6$; synthetic against augmentation $-5.5$ [$-6.8$, $-4.6$]). The benefit therefore comes from the synthetic images and not from additional training rows. At $n=100$ no regime reads: all are above 73\% CER, and the 1.8-point gain is of no practical value. The curve places the crossover between 1,000 and 4,010 labelled lines; we have not located it more precisely. As an illustration of annotation efficiency, interpolating the real-only curve log-linearly between 1,000 and 4,010 lines, 1,000 real lines plus synthetic lines (22.3 CER) read about as well as roughly 1,800 real lines alone, that is, the synthetic lines are worth on the order of 800 additional annotated lines at this budget; with three budgets this is a rough estimate, not a measurement.

On Muharaf the picture is simpler: synthetic lines lower CER at every budget, by $5.6$ [4.4, 6.7], $10.0$ [8.9, 11.0] and $11.0$ [8.6, 13.7] points at 100, 1,000 and 4,010 lines, whereas augmentation showed no consistent benefit across budgets (Fig.~\ref{fig:budget}b). A model fine-tuned on 1,000 real lines plus synthetic lines even transfers better to Muharaf than one fine-tuned on all 4,010 real lines without them (63.6 against 72.8), although at home the larger real set is better (14.8 against 22.3).

\begin{table*}[t]
\caption{Label budget (TrOCR): CER (\%, mean $\pm$ standard deviation over draws) on the clean HICMA test for real lines only, with augmented copies and with synthetic lines, paired differences (points [95\% interval]), and CER on Muharaf.}\label{tab:budget}
\footnotesize\setlength{\tabcolsep}{3.5pt}
\begin{tabular}{@{}rcccccccc@{}}
\toprule
 & & \multicolumn{3}{c}{HICMA test} & \multicolumn{2}{c}{Paired difference} & \multicolumn{2}{c}{Muharaf} \\
\cmidrule(lr){3-5}\cmidrule(lr){6-7}\cmidrule(lr){8-9}
$n$ real lines & Draws & real & + aug. & + synth. & synth. $-$ real & synth. $-$ aug. & real & + synth. \\
\midrule
100 & 2 & 75.3 $\pm$ 1.1 & 76.2 $\pm$ 0.4 & 73.5 $\pm$ 0.5 & $-$1.8 [$-$2.9, $-$0.9] & $-$2.8 [$-$3.6, $-$1.9] & 79.8 $\pm$ 0.1 & 74.2 $\pm$ 0.9 \\
1,000 & 5 & 27.7 $\pm$ 2.3 & 27.9 $\pm$ 1.6 & 22.3 $\pm$ 0.8 & $-$5.4 [$-$7.3, $-$3.7] & $-$5.5 [$-$6.8, $-$4.6] & 73.6 $\pm$ 0.9 & 63.6 $\pm$ 0.9 \\
4,010 & 5 & 14.8 $\pm$ 0.1 & 14.4 $\pm$ 0.3 & 14.5 $\pm$ 0.3 & $-$0.3 [$-$0.9, 0.4] & +0.1 [$-$0.5, 1.0] & 72.8 $\pm$ 2.8 & 61.8 $\pm$ 1.2 \\
\bottomrule
\end{tabular}
\end{table*}

\subsection{External collection}\label{sec:external}

Without any adaptation to Muharaf, all regimes read poorly in absolute terms (CER from 60 to 86; Table~\ref{tab:main}), as expected for a kind of writing and an image domain far from the training data. The ordering is nevertheless informative. For TrOCR, D1S is 11.0 [8.6, 13.7] points better than D1, D3 is 8.5 [6.2, 11.4] better, and D2-large is 3.5 [0.8, 6.2] worse. For QARI-OCR, D3 is 13.8 [4.6, 23.7] points better than D1 but the spread over seeds is large (SD 13.2 for D1, 4.9 for D3). Depending on the regime, 10\% to 13\% of the Muharaf lines read by TrOCR and 7\% to 11\% of those read by QARI-OCR have more than 100\% line error, and QARI-OCR occasionally produces outputs up to 80 times longer than the reference (Table~\ref{tab:muharaf}); these runaway outputs inflate its Muharaf CER and its variance, so its Muharaf numbers should be read as less reliable than TrOCR's.

Synthetic lines thus help transfer to another historical collection even where they are neutral at home, an effect we would not have found from the home test set alone. Interpretation needs care: the effect is about 10 points on a CER that stays above 60, and Muharaf has no page structure, so its intervals are optimistic.

\begin{table}[t]
\caption{Failure modes on Muharaf (mean over seeds): CER, share of lines with more than 100\% line error, share of outputs longer than twice the reference, and maximum output-to-reference length ratio.}\label{tab:muharaf}
\small\setlength{\tabcolsep}{3pt}
\begin{tabular}{@{}lrrrr@{}}
\toprule
Model & CER & $>$100\% & $>$2$\times$ len. & Max ratio \\
\midrule
TrOCR D1 & 72.8 & 13 & 7 & 18 \\
TrOCR D1S & 61.8 & 10 & 4 & 28 \\
TrOCR D3 & 64.3 & 10 & 3 & 13 \\
TrOCR D2-large & 76.3 & 12 & 4 & 22 \\
QARI D1 & 82.0 & 8 & 5 & 29 \\
QARI D3 & 68.2 & 7 & 5 & 46 \\
QARI D2-large & 86.3 & 11 & 8 & 80 \\
\bottomrule
\end{tabular}
\end{table}

\subsection{Which properties of the synthetic lines matter?}\label{sec:controls}

\begin{figure*}[t]
\centering
\includegraphics[width=\textwidth]{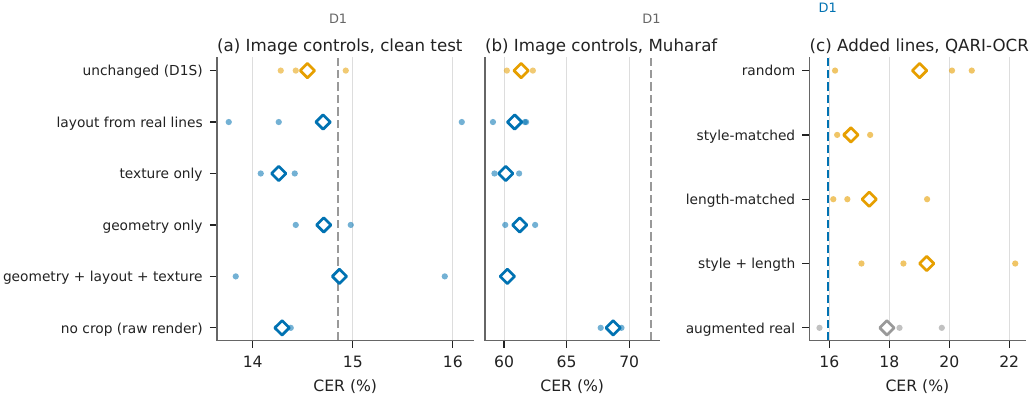}
\caption{Properties of the synthetic lines. (a,b) TrOCR trained on D1S with the synthetic images modified one factor at a time, on the clean test (a) and Muharaf (b); dots are seeds, diamonds are means, the dashed line is D1. (c) QARI-OCR with 3,000 added lines chosen in different ways; the dashed line is D1.}
\label{fig:controls}
\end{figure*}

RQ2 contrasts the composition of the added lines with the appearance of their images (Fig.~\ref{fig:controls}).

\textbf{Style and text statistics (QARI-OCR).} With the amount of added data fixed at 3,000 lines on top of D2, CER is $19.0\pm2.5$ for random synthetic lines, $16.7\pm0.6$ for lines in the styles present in HICMA (Thuluth, Diwani), $17.3\pm1.7$ for lines matched to the real length and character distributions, $19.2\pm2.7$ for both, and $17.9\pm2.1$ for augmented real lines (Table~\ref{tab:e3}). Style matching has the best mean and the smallest variance, and lowers the Thuluth CER from 57.6 to 47.9, but no contrast with random lines excludes zero (style $-2.3$ [$-7.2$, 1.6]). With three seeds and the seed spread observed here the direction is consistent with the hypothesis that style mismatch costs accuracy, but the evidence is not conclusive: combining style and length matching removes the difference ($+0.2$ [$-5.4$, 6.5]). Matching text statistics by subsampling cannot remove the lexical mismatch between conversational synthetic text and HICMA's religious and literary text, because the pool contains only 6,340 lines.

\textbf{Image properties (TrOCR).} Each control changes one property of the synthetic images of D1S and keeps rows, order and labels fixed (Table~\ref{tab:e4}). On the clean test, the 95\% intervals for all five image-control contrasts included zero (Table~\ref{tab:e4}). On Muharaf two effects stand out. Using the raw, uncropped render is worse by 7.3 [6.3, 8.5] points, so the ink-box crop matters for transfer even though it does not at home. Adding realistic texture alone changes CER by $-1.2$ [$-2.0$, $-0.6$] points relative to the unchanged lines, and combining geometry, layout and texture by $-1.1$ [$-2.4$, 0.2], within noise. Changing only the geometry or the layout does nothing measurable. In summary, we found no conclusive change in in-domain accuracy from the image transformations tested, whereas the transfer to another collection responds to scale and, mildly, to texture.

\begin{table*}[t]
\caption{Image controls (TrOCR, three seeds): CER (\%) and paired difference to the unchanged synthetic lines (points [95\% interval]) on the clean test and on Muharaf.}\label{tab:e4}
\small
\begin{tabular}{@{}lcccc@{}}
\toprule
 & \multicolumn{2}{c}{HICMA test} & \multicolumn{2}{c}{Muharaf} \\
\cmidrule(lr){2-3}\cmidrule(lr){4-5}
Variant & CER & vs D1S & CER & vs D1S \\
\midrule
unchanged synthetic lines (D1S) & 14.5 $\pm$ 0.3 & --- & 61.4 $\pm$ 1.1 & --- \\
layout drawn from real lines & 14.7 $\pm$ 1.2 & +0.1 [$-$0.7, 1.7] & 60.8 $\pm$ 1.5 & $-$0.5 [$-$2.5, 1.4] \\
texture only & 14.3 $\pm$ 0.2 & $-$0.3 [$-$1.5, 0.4] & 60.1 $\pm$ 1.0 & $-$1.2 [$-$2.0, $-$0.6] \\
geometry only & 14.7 $\pm$ 0.3 & +0.2 [$-$1.2, 0.9] & 61.2 $\pm$ 1.2 & $-$0.1 [$-$1.8, 2.0] \\
geometry + layout + texture & 14.9 $\pm$ 1.0 & +0.3 [$-$0.6, 1.7] & 60.3 $\pm$ 0.3 & $-$1.1 [$-$2.4, 0.2] \\
no ink-box crop (raw render) & 14.3 $\pm$ 0.1 & $-$0.2 [$-$1.5, 0.5] & 68.7 $\pm$ 0.9 & +7.3 [6.3, 8.5] \\
\bottomrule
\end{tabular}
\end{table*}

\begin{table*}[t]
\caption{Added-line selections (QARI-OCR, three seeds, 3,000 added lines): CER (\%), paired difference to random synthetic lines (points [95\% interval]) and per-style CER.}\label{tab:e3}
\small
\begin{tabular}{@{}lcccrr@{}}
\toprule
Added lines & CER & vs random & Naskh & Thuluth & Diwani \\
\midrule
random synthetic lines & 19.0 $\pm$ 2.5 & --- & 10.4 & 57.6 & 25.8 \\
style-matched (Thuluth, Diwani) & 16.7 $\pm$ 0.6 & $-$2.3 [$-$7.2, 1.6] & 9.5 & 47.9 & 26.1 \\
length- and character-matched & 17.3 $\pm$ 1.7 & $-$1.7 [$-$7.8, 2.5] & 9.9 & 48.8 & 29.5 \\
style + length matched & 19.2 $\pm$ 2.7 & +0.2 [$-$5.4, 6.5] & 11.0 & 56.3 & 27.3 \\
augmented real lines (no synthetic) & 17.9 $\pm$ 2.1 & $-$1.1 [$-$5.2, 2.0] & 9.5 & 52.1 & 37.1 \\
\bottomrule
\end{tabular}
\end{table*}

\subsection{Domain distance}\label{sec:distance}

\begin{figure*}[t]
\centering
\includegraphics[width=0.82\textwidth]{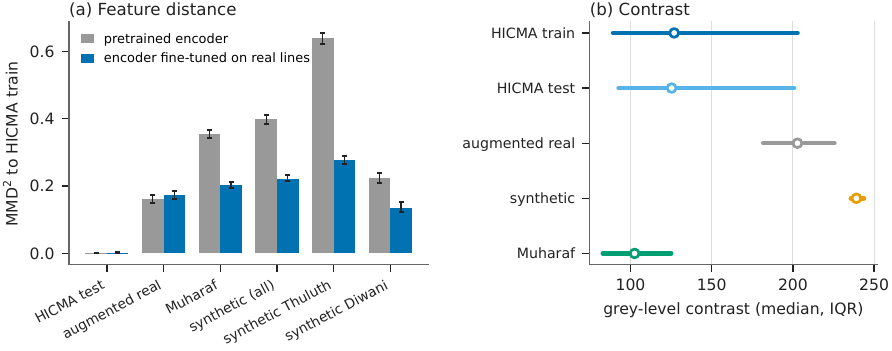}
\caption{Domain distance to the HICMA training lines. (a) MMD$^2$ with 95\% intervals for the pretrained encoder and for the encoder fine-tuned on real lines. (b) Grey-level contrast (median and interquartile range) of each set.}
\label{fig:distance}
\end{figure*}

For RQ3 we measure the distance between the HICMA training lines and each other set with frozen encoder features, using a cross-validated domain classifier (AUROC) and MMD$^2$ with an RBF kernel (Fig.~\ref{fig:distance}). The classifier saturates: synthetic lines and Muharaf are separated from HICMA with AUROC 1.00, so it cannot rank them, whereas the HICMA test lines, which come from the same source, are at 0.59. MMD$^2$ does rank them: augmented real lines are closest (0.17), and synthetic lines (0.22) and Muharaf (0.20) are about equally far for the encoder fine-tuned on real lines. The synthetic lines are also distinct in simple statistics: contrast is nearly constant (median 239 against 127 for real lines) and the background noise is lower.

These distances do not explain the transfer results. Synthetic lines are as far from HICMA as Muharaf is, yet they help on Muharaf and are neutral at home. Per style, Thuluth is farther than Diwani (MMD$^2$ 0.28 against 0.14), but D3 is worse than D1 on both Thuluth and Diwani for TrOCR (by 6.3 and 15.8 points) while for QARI-OCR it is worse on Thuluth and better on Diwani. With two styles and 19 Diwani test lines this is not a test of prediction, and the direction depends on the model, so we report the distances as descriptive and do not claim that they predict transfer.

\subsection{Error analysis}\label{sec:errors}

\begin{figure*}[t]
\centering
\includegraphics[width=0.88\textwidth]{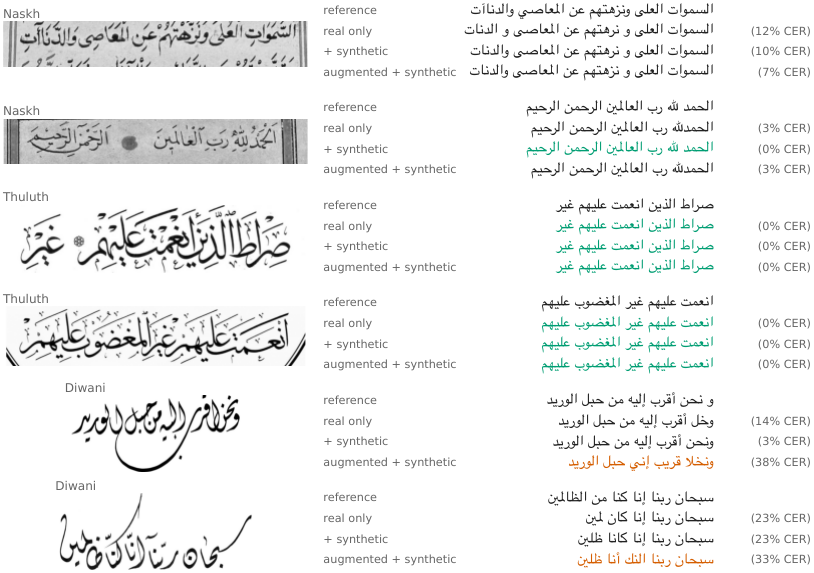}
\caption{Randomly drawn clean-test lines (two per style, fixed seed, no selection) with the reference and the output of three TrOCR regimes (seed 0). Green: exact; red: line CER above 25\%.}
\label{fig:examples}
\end{figure*}

Table~\ref{tab:errors} decomposes the errors. For TrOCR, D1 and D1S are alike in substitutions, deletions and insertions, as the equivalence result suggests; D3 and D2-large raise substitutions and insertions together and read fewer lines exactly (11.9\% and 8.4\% against 17.0\%). Output lengths are close to the reference for all TrOCR regimes. Among the substitutions of D1, 19--25\% are confusions between alef forms and 16--24\% are between letters that differ only in their dots or are close in shape; the extra substitutions of D3 and D2-large are mostly of other kinds (65\% and 74\% of their substitutions), that is, not the usual orthographic confusions of Arabic recognisers but unsystematic misreadings. QARI-OCR trained on augmented lines inserts more (6.1 to 6.4\% against 5.2\%), which accounts for most of its deficit against D1. Per style (Table~\ref{tab:style}), Naskh is read well by every model (8 to 13\% CER for D1 and D3), Thuluth is much harder (32 to 48\%), and Diwani, with 19 lines, varies widely and should not be over-read. Synthetic lines do not noticeably help the styles that they contain: for TrOCR, D1S is within one point of D1 on Naskh and Thuluth and 4 points better on Diwani, a difference with little support given its test size. Figure~\ref{fig:examples} shows randomly drawn test lines.

\begin{table}[t]
\caption{Error types on the clean test (percentage of reference characters, mean over seeds): substitutions, deletions, insertions, ratio of output to reference length, and share of lines read exactly.}\label{tab:errors}
\footnotesize\setlength{\tabcolsep}{2.5pt}
\begin{tabular}{@{}lrrrrrr@{}}
\toprule
Model & CER & Sub. & Del. & Ins. & Len. & Exact \\
\midrule
TrOCR D1 & 14.8 & 6.6 & 5.5 & 2.8 & 0.97 & 17.0 \\
TrOCR D1S & 14.5 & 6.2 & 5.6 & 2.7 & 0.97 & 17.8 \\
TrOCR D3 & 19.8 & 9.2 & 6.6 & 4.0 & 0.97 & 11.9 \\
TrOCR D2-large & 29.3 & 14.3 & 9.3 & 5.7 & 0.96 & 8.4 \\
QARI D1 & 15.9 & 5.4 & 5.3 & 5.2 & 1.00 & 19.0 \\
QARI D3 & 17.3 & 6.2 & 5.0 & 6.1 & 1.01 & 15.0 \\
QARI D2-large & 17.5 & 6.1 & 5.0 & 6.4 & 1.01 & 16.0 \\
\bottomrule
\end{tabular}
\end{table}

\begin{table}[t]
\caption{Per-style CER (\%, mean over seeds) on the clean test (Naskh 366, Thuluth 89, Diwani 19 lines), macro-average over the three styles, CER on text-novel lines and WER.}\label{tab:style}
\footnotesize\setlength{\tabcolsep}{2.5pt}
\begin{tabular}{@{}lrrrrrr@{}}
\toprule
Model & Naskh & Thuluth & Diwani & Macro & Novel & WER \\
\midrule
TrOCR D1 & 9.4 & 32.3 & 43.0 & 28.2 & 14.8 & 38.6 \\
TrOCR D1S & 9.1 & 33.0 & 38.9 & 27.0 & 14.4 & 38.1 \\
TrOCR D3 & 13.4 & 38.5 & 58.9 & 37.0 & 19.5 & 47.6 \\
TrOCR D2-large & 23.6 & 44.9 & 67.4 & 45.3 & 29.6 & 59.3 \\
QARI D1 & 8.1 & 45.5 & 41.7 & 31.8 & 15.0 & 39.8 \\
QARI D3 & 9.9 & 48.0 & 33.6 & 30.5 & 16.9 & 44.1 \\
QARI D2-large & 10.8 & 46.5 & 27.1 & 28.1 & 17.5 & 44.0 \\
\bottomrule
\end{tabular}
\end{table}

\textbf{Robustness.} The ranking of regimes is the same under the looser normalisation profile (TrOCR D1, D1S, D3, D2-large: 13.1, 12.8, 17.8, 27.1; QARI-OCR D1, D3, D2-large: 14.1, 15.3, 15.5), on the text-novel lines (Table~\ref{tab:style}) and under macro-averaging over the three styles.

\section{Discussion}\label{sec:discussion}

\textbf{When does synthetic calligraphy help?} Our data supports a conditional answer. With 4,010 labelled lines, adding synthetic lines at the natural real-style mix met the equivalence criterion for TrOCR on HICMA. When labels are scarcer (1,000 lines) they are worth about five CER points, which a volume-matched augmentation of the same lines does not give. Whatever the budget, they improve zero-shot transfer to an independent historical collection by 6 to 11 points. The conclusion that synthetic data does not help, which a single comparison against the common mixing recipe would give, is an artefact of that recipe's style-balancing augmentation, and the conclusion that it helps, which a comparison against the same recipe without synthetic lines would give, is an artefact of the opposite choice of control. This is why we insist on the decomposition.

\textbf{Why does the benefit change with the budget and the target?} We cannot say with certainty. A reading consistent with the data is that synthetic lines add examples of letterforms, ligatures and text that a small real set lacks, which matters when labels are few or the target differs from the training collection, and add little when 4,010 in-domain lines already cover the test distribution. We tested explanations in the data, not only in the model: matching the style of the added lines points in the expected direction, which agrees with the style mismatch hypothesis, but the evidence is not conclusive. We found no conclusive change in HICMA CER from the image transformations tested. The feature distances did not consistently track transfer gains across the comparisons examined. We therefore do not claim a mechanism. The one consistent signal is that preserving the scale and context of the writing, by cropping, matters for transfer, and that texture helps slightly.

\begin{table*}[t]
\caption{Summary of evidence by hypothesis. Each hypothesis can be refuted by the criterion in the last column.}\label{tab:hyp}
\small
\raggedright
\begin{tabular}{@{}>{\raggedright\arraybackslash}p{0.27\textwidth}>{\raggedright\arraybackslash}p{0.36\textwidth}>{\raggedright\arraybackslash}p{0.11\textwidth}>{\raggedright\arraybackslash}p{0.17\textwidth}@{}}
\toprule
Hypothesis & Evidence & Verdict & Refuted if \\
\midrule
Style mismatch explains part of the negative transfer & Style-matched added lines are $-2.3$ points against random lines, interval includes zero (three seeds) & Inconclusive & No change when styles match \\
Distance between representations predicts transfer & MMD$^2$ and AUROC separate the domains; with two styles the direction of D3 against D1 differs between models & Not supported & Weak predictive value \\
Synthetic usefulness depends on model competence & Only TrOCR was evaluated under D1S. The scratch-trained models failed to learn adequately, so the independent effect of model competence could not be estimated. & Inconclusive & Same effect in all competent models \\
Utility depends on the labelled-real budget & $-5.4$ points at 1,000 lines, $-0.3$ at 4,010; augmentation does not help at either & Supported & No crossover or benefit at low budgets \\
Domain-aware selection beats indiscriminate mixing & Not tested & Open & No consistent gain across seeds \\
\bottomrule
\end{tabular}
\end{table*}

\textbf{Practical implications.} For annotation planning on historical Arabic, the evidence suggests that with about a thousand labelled lines synthetic lines are worth adding, whereas with several thousand the effort is better spent elsewhere, for example on a better recogniser: fine-tuning a pretrained transformer reaches 14.8 CER on HICMA, where a CNN--CTC model trained from scratch on the same lines does not read. The mixing recipe matters: style-balancing by offline augmentation was harmful, so a synthetic condition should be compared with its own control and not with the old recipe.

\subsection{Limitations}\label{sec:limits}
\textbf{Scope of recognisers.} Two recognisers are studied; both are large and pretrained. We could not obtain a competent CTC model trained from scratch on 4,010 real lines, so the conclusions do not extend to small recurrent recognisers, for which synthetic data may matter more. \textbf{Data.} The real test comes from one collection with a Naskh majority and tiny Diwani, Kufic and Muhaqqaq test sets; per-style results are indicative. The synthetic corpus has three styles, no Naskh and modern conversational text, so the style- and text-matching experiments test only what this corpus can offer. A text-matched rendering or Naskh synthesis would be a different dataset and a separate study. \textbf{Budget curve.} Three budgets give a coarse picture; the crossover between 1,000 and 4,010 lines is not located, and at 100 lines no model reads. \textbf{External validity.} Muharaf is one collection of a different kind of writing, its absolute error stays above 60\%, its intervals are over lines only, and QARI-OCR's results there are affected by runaway outputs. \textbf{Training budget.} TrOCR regimes used 8,000 optimisation steps each, whereas QARI-OCR regimes used 750. TrOCR D3 and D2-large were still improving at 8,000 steps, so their estimated penalties may depend on the stopping point. \textbf{Replication.} The added-line selection and image controls use three seeds and the 100-line budget two draws, so the corresponding contrasts have wide intervals; where intervals include zero we call the result inconclusive and not null. \textbf{Audit.} Duplicate pairs were adjudicated by ink overlap and visual inspection, without independent review, and the decisions will be released; independent verification would strengthen them. \textbf{Method.} We did not test target-aware selection or weighting of synthetic lines, which would be the natural next step if domain similarity can be made predictive.

\section{Conclusion}\label{sec:conclusion}
We asked when synthetic calligraphy helps a recogniser read real historical Arabic. On a rebuilt, duplicate-audited benchmark with paired contrasts, equivalence testing and controls that fix the amount of data and the share of real lines, the answer is conditional. With the full set of 4,010 labelled lines synthetic lines met the equivalence criterion for TrOCR; with 1,000 lines they reduced TrOCR CER by about five points where augmentation of the same lines did not; and for TrOCR, synthetic lines reduced Muharaf CER by 5.6 to 11.0 points across the three budgets, although CER remained above 60\%. In our comparisons, the loss of the common mixing recipe was associated with its style-balancing augmentation rather than with the synthetic images. Which properties of the synthetic lines produce the benefit remains open: image scale matters for transfer, style matching is suggestive, and the feature distances examined did not consistently explain the observed transfer gains. We will release the manifest, the duplicate adjudication, the clean split, the per-line predictions of every run and the analysis scripts so that these questions can be tested under the same controls.

\backmatter

\bmhead{Acknowledgements}
The authors acknowledge the support of the AI, DS and Computing Hub, the University Research Board and the Maroun Semaan Faculty of Engineering and Architecture at the American University of Beirut.

\section*{Declarations}
\textbf{Funding.} No external grant or award supported this work; institutional support is acknowledged above.\\
\textbf{Conflict of interest.} The authors have declared no conflicts of interest.\\
\textbf{Ethics approval and consent to participate.} Not applicable.\\
\textbf{Consent for publication.} Not applicable.\\
\textbf{Data availability.} HICMA is publicly available at \url{https://hicma.net} (CC BY-NC 4.0). Muharaf is available under a CC BY-NC-SA licence~\cite{saeed2024muharaf}. We used the CalligraNet synthetic dataset described in~\cite{ariss2026csad}. The line manifest, the duplicate adjudication (the decisions for the 279 manually assessed pairs and the 84 automatic matches), the clean split and the per-line predictions of all runs are not yet public; they will be added to the repository below, and we will cite a stable release when they are.\\
\textbf{Code availability.} The CalligraNet project repository is publicly accessible at \url{https://github.com/LineIntegralx/CalligraNet}. We plan to archive the scripts used to train and evaluate the models and reproduce the tables and figures in a versioned release.\\
\textbf{Author contributions.} O.R., T.F., D.K., L.A., and T.C. contributed equally: they designed and ran the experiments, analysed the results and wrote the manuscript. M.A. provided the idea, supervised the project and reviewed the manuscript. All authors reviewed and approved the final version.

\bibliography{refs}

\end{document}